\documentclass[10pt,twocolumn,letterpaper]{article}
\usepackage{amssymb}
\newcommand{\yes}{\ensuremath{\checkmark}}

\usepackage[pagenumbers]{cvpr} 

\usepackage[T1]{fontenc}
\usepackage{multirow,array}
\ifdefined\DeclareUnicodeCharacter
  \DeclareUnicodeCharacter{2011}{\mbox{-}}
\fi

\newcommand{\sportmmgraphic}[2][0.85in]{%
  \IfFileExists{#2}{%
    \includegraphics[width=\textwidth]{#2}%
  }{%
    \PackageWarningNoLine{sportsmm}{Missing graphic #2}%
    \fbox{\parbox[c][#1][c]{0.94\textwidth}{\centering
      Missing graphic\par\nolinkurl{#2}}}%
  }%
}

\definecolor{cvprblue}{rgb}{0.21,0.49,0.74}
\usepackage[pagebackref,breaklinks,colorlinks,allcolors=cvprblue]{hyperref}

\def\confName{CVPR}
\def\confYear{2027}

\title{SportsMM: A Sports Multimodal Understanding Benchmark with Controller-Augmented Reasoning Agent}

\author{
Shijie Zhang$^{1,*}$,
Zongjian Wu$^{1,*}$,
Tong Zhang$^{1}$,
Lei Zhang$^{1,\dagger}$\\
$^{1}$School of Microelectronics and Communication Engineering, Chongqing University\\
Chongqing 400044, China\\
{\tt\small \{202512131128, zongjianwu, 20254654\}@stu.cqu.edu.cn}\\
{\tt\small leizhang@cqu.edu.cn}
}

\newcommand{\sportmmpagegraphic}[3][1.45in]{%
  \IfFileExists{#3}{%
    \includegraphics[width=\textwidth,height=#2,keepaspectratio]{#3}%
  }{%
    \sportmmgraphic[#1]{#3}%
  }%
}

\makeatletter
\newbox\sportmm@pagetop
\newdimen\sportmm@topheight
\newcount\sportmm@preparedpage
\newcount\sportmm@activepage
\newcommand{\SportMMPageTop}[2]{%
  \expandafter\gdef\csname sportmm@top@#1\endcsname{#2}%
}
\newcommand{\sportmm@preparetop}{%
  \if@fcolmade\else
    \ifnum\c@page=\sportmm@preparedpage\else
      \global\sportmm@preparedpage=\c@page
      \global\setbox\sportmm@pagetop=\box\voidb@x
      \global\sportmm@activepage=-1
      \@ifundefined{sportmm@top@\number\c@page}{}{%
        \global\sportmm@activepage=\c@page
        \global\setbox\sportmm@pagetop=\vbox{%
          \hsize=\textwidth \linewidth=\textwidth \columnwidth=\textwidth
          \@parboxrestore\normalfont\normalsize
          \ifdefined\nolinenumbers\nolinenumbers\fi
          \begin{minipage}{\textwidth}%
            \csname sportmm@top@\number\c@page\endcsname
          \end{minipage}%
        }%
        \global\sportmm@topheight=\dimexpr
          \ht\sportmm@pagetop+\dp\sportmm@pagetop+\dbltextfloatsep\relax
        \ifdim\sportmm@topheight>\dimexpr\textheight-6\baselineskip\relax
          \PackageError{sportsmm}{Page \thepage\space panel leaves too little text space}%
            {Reduce the image height limits in SportMMPageTop for this page.}%
        \fi
        \global\advance\@colht by -\sportmm@topheight
        \global\@colroom=\@colht
        \global\vsize=\@colht
        \typeout{SPORTSMM PAGE \thepage: TOP=\the\sportmm@topheight; TEXT=\the\@colht}%
      }%
    \fi
  \fi
}
\newcommand{\sportmm@placetop}{%
  \ifvoid\sportmm@pagetop\else
    \ifnum\sportmm@activepage=\c@page
    \setbox\@outputbox=\vbox to\textheight{%
      \box\sportmm@pagetop
      \vskip\dbltextfloatsep
      \nointerlineskip
      \unvbox\@outputbox
    }%
    \global\setbox\sportmm@pagetop=\box\voidb@x
    \global\sportmm@activepage=-1
    \else
      \PackageError{sportsmm}{Scheduled page-top block reached the wrong page}%
        {Check for packages that replace the two-column output routine.}%
    \fi
  \fi
}
\AtBeginDocument{%
  \AddToHook{cmd/@startdblcolumn/after}[sportsmm-main-page-top]{\sportmm@preparetop}%
  \AddToHook{cmd/@combinedblfloats/after}[sportsmm-main-page-top]{\sportmm@placetop}%
}
\makeatother

\SportMMPageTop{2}{%
\begin{minipage}{\textwidth}
\captionsetup{type=figure}

\centering
\includegraphics[width=1\linewidth,height=0.3\textheight]{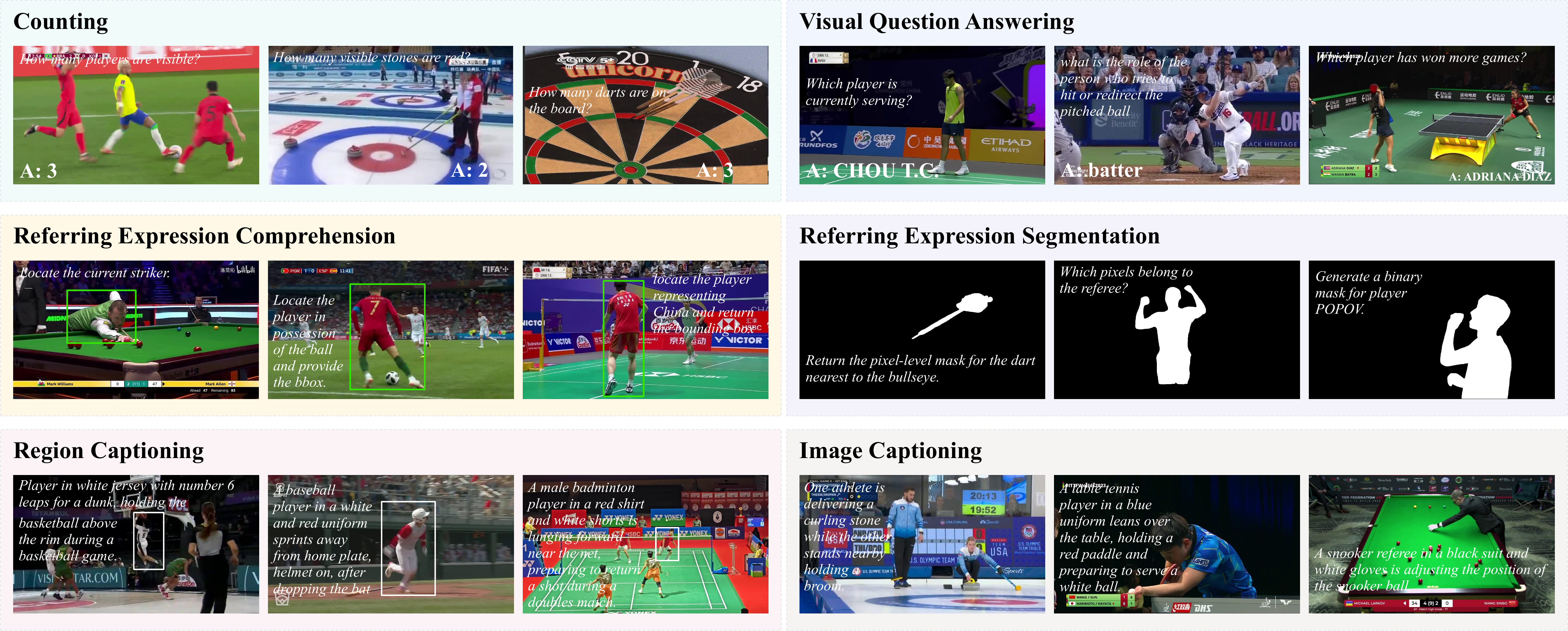}
\caption{ Tasks and examples in SportsMM. SportsMM covers six tasks, including Counting, Visual Question Answering (VQA), Referring Expression Comprehension (REC), Referring Expression Segmentation (RES), Region Captioning, and Image Captioning. The figure shows representative examples of each task.}
\label{fig:dataset_visualization}
\end{minipage}
}
\SportMMPageTop{3}{%
\begin{minipage}{\textwidth}
\captionsetup{type=figure}
\centering
\sportmmpagegraphic{0.28\textheight}{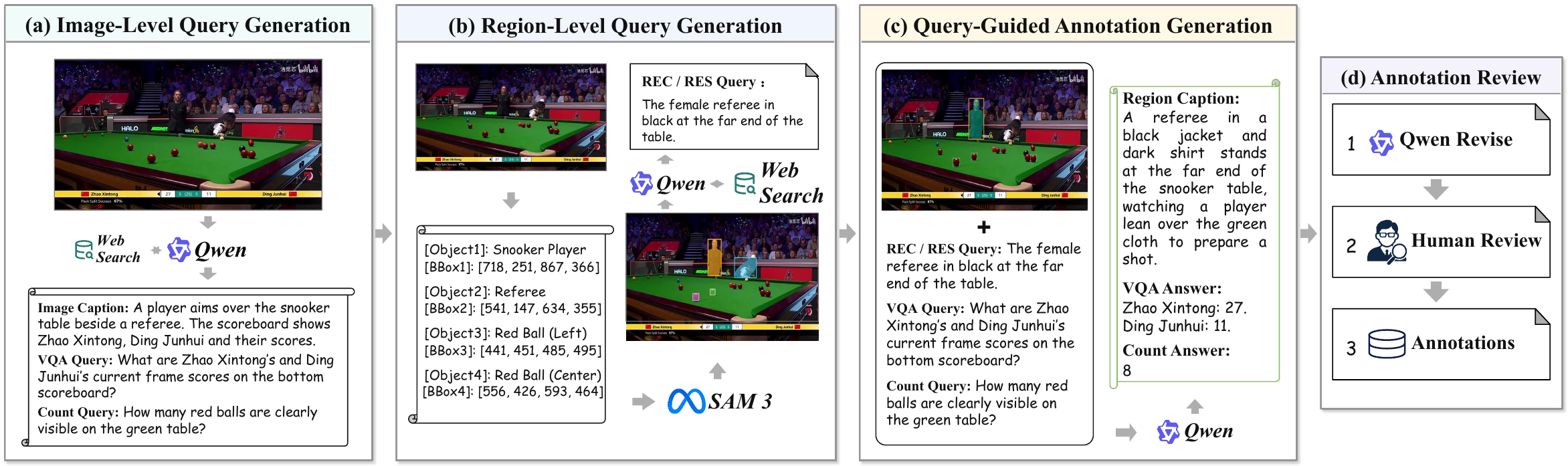}
\caption{SportsMM annotation pipeline. Qwen3.8 generates queries and annotations guided by spatial relations, sports rules, and visible match states, supported by web search and SAM 3. Model self-checking and human correction refine annotations}
\label{fig:construction}
\end{minipage}
}

\SportMMPageTop{4}{%

\par\vspace{\floatsep}
\begin{minipage}{\textwidth}
\captionsetup{type=table}
\centering
\caption{Comparison of SportsMM with existing sports benchmarks. We compare input modalities, sport coverage, supported tasks, and understanding dimensions. SportsMM unifies six complementary image understanding tasks across multiple sports, covering three understanding dimensions: spatial relations, sports rules, and game states.}
\label{tab:comparison}
\setlength{\tabcolsep}{4pt}
\resizebox{\linewidth}{!}{%
\begin{tabular}{l*{9}{c}*{3}{>{\centering\arraybackslash}m{3.8em}}}
\toprule
\multirow{2}{*}{Dataset} & \multirow{2}{*}{Venue} &
\multirow{2}{*}{Modality} & \multirow{2}{*}{Sport Types} &
\multicolumn{6}{c}{Supported Tasks} &
\multicolumn{3}{c}{Understanding Dimensions}\\
\cmidrule(lr){5-10}\cmidrule(lr){11-13}
& & & & VQA & REC & RES & Counting &
Global Captioning & Region Captioning &
Spatial & Rule & State\\
\midrule
SportsMOT & ICCV'23 & Video & Multi-sport
& - & - & - & - & - & - & \yes & - & -\\
SoccerNet & CVPRW'18 & Video & 1
& - & - & - & - & - & - & - & - & \yes\\
SportQA & NAACL'24 & Text & Multi-sport
& - & - & - & - & - & - & - & \yes & -\\
SPORTU & ICLR'25 & Video + Text & Multi-sport
& \yes & - & - & - & - & - & \yes & \yes & \yes\\
CultSportQA & EMNLP'25 & Image + Text & Multi-sport
& \yes & - & - & \yes & - & - & - & \yes & -\\
SoccerBench & ACM MM'25 & Image + Video + Text & 1
& \yes & - & - & \yes & - & - & \yes & \yes & \yes\\
SportR & ICLR'26 & Image + Video + Text & Multi-sport
& \yes & \yes & - & - & - & - & \yes & \yes & \yes\\
FSBench & CVPR'25 & Video + Text & 1
& \yes & - & - & - & \yes & - & - & \yes & \yes\\
\midrule
\textbf{SportsMM} & - & Image + Text & Multi-sport
& \yes & \yes & \yes & \yes & \yes & \yes & \yes & \yes & \yes\\
\bottomrule
\end{tabular}%
}
\par\smallskip
\end{minipage}
}

\SportMMPageTop{5}{%
\begin{minipage}{\textwidth}
\captionsetup{type=figure}
\centering
\includegraphics[width=\linewidth]{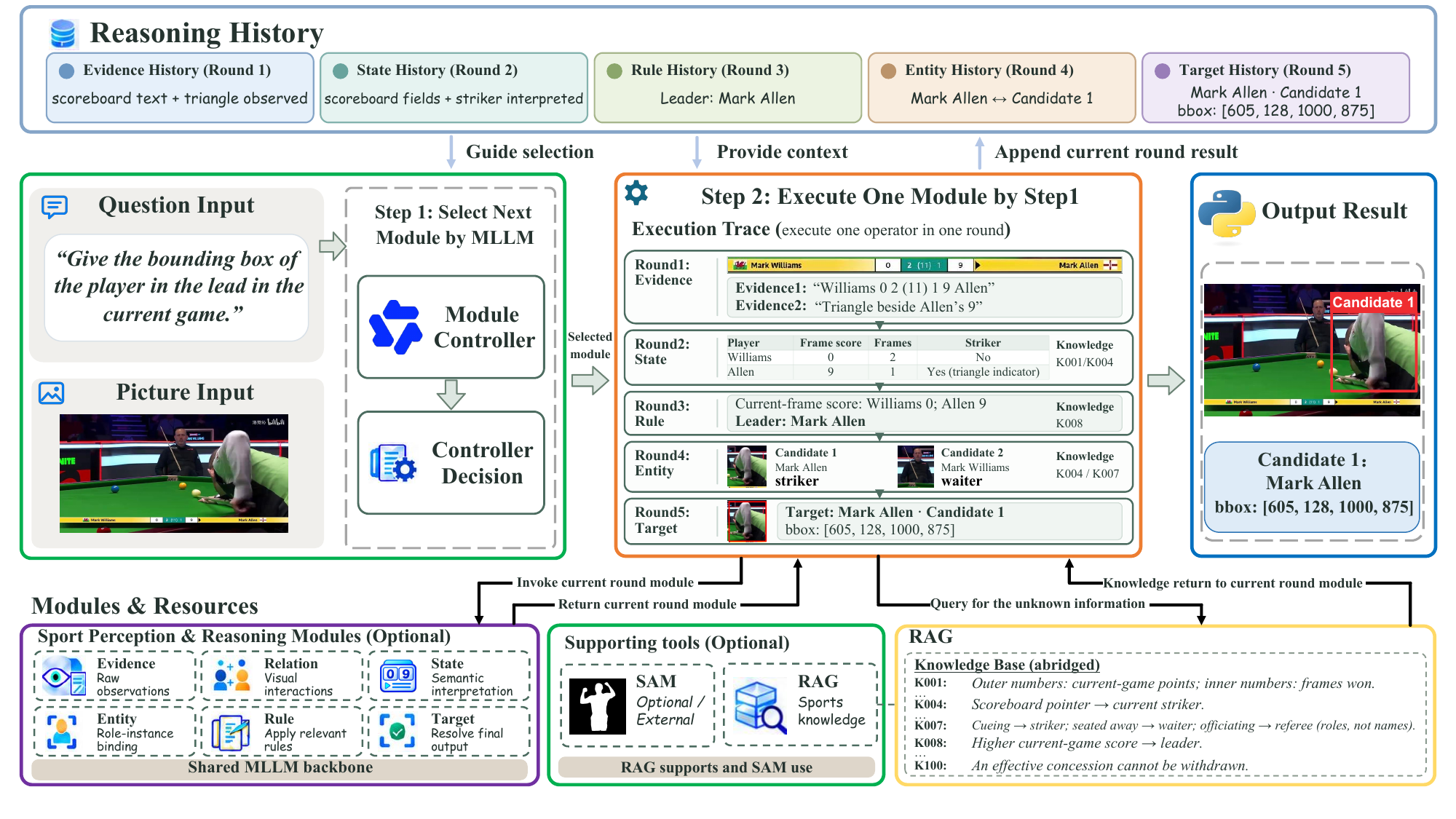}
\caption{CASRA Architecture Overview. We use a dynamic controller to adaptively select specialized reasoning modules, incorporating retrieved sports knowledge to progressively construct reasoning chains for sports understanding.}
\label{fig:sportagent_framework}
\end{minipage}
}

\SportMMPageTop{7}{%
\begin{minipage}{\textwidth}
\captionsetup{type=table}
\centering
\caption{Baseline performance comparison across different MLLMs on proposed SportsMM. Best results are in bold.}
\label{tab:baseline}
\small
\setlength{\tabcolsep}{3.5pt}

\resizebox{\textwidth}{!}{%
\begin{tabular}{lccccccccc}
\toprule
Model
& VQA Acc.
& REC Acc.@0.5
& REC mIoU
& RES mIoU
& RES P@0.5
& Counting Acc.
& Global Cap.
& Region Cap.
& Avg \\
\midrule

\multicolumn{10}{l}{\textit{Closed-source Models}} \\
\midrule

Claude Sonnet 4.6
& \textbf{76.86} & 52.56 & 46.18 & 56.51 & 62.67
& 60.96 & 71.00 & \textbf{75.50} & 65.64 \\

GPT-5.6-luna
& 74.46 & 58.18 & 49.95 & 58.95 & 64.33
& 47.88 & 73.67 & 71.67 & 64.20 \\

GPT-5.4-mini
& 70.62 & 31.21 & 31.87 & 40.13 & 44.33
& 46.04 & 75.33 & 64.17 & 53.30 \\

\midrule
\multicolumn{10}{l}{\textit{Open-source Models}} \\
\midrule

InternVL3-38B~\cite{zhu2025internvl3}
& 70.62 & 38.45 & 35.56 & 32.31 & 30.67
& 53.22 & \textbf{76.00} & 71.33 & 55.88 \\

LLaVA-NeXT-34B~\cite{liu2024llavanext}
& 49.52 & 33.58 & 32.06 & 37.60 & 40.00
& 42.54 & 48.33 & 42.17 & 42.38 \\

Qwen2.5-VL-7B-Instruct
& 63.43 & 55.31 & 48.54 & 53.47 & 57.67
& 44.75 & 70.83 & 64.50 & 58.28 \\

InternVL3-8B~\cite{zhu2025internvl3}
& 61.03 & 30.59 & 31.07 & 31.79 & 34.00
& 44.20 & 71.33 & 68.33 & 49.22 \\

Muse Glimmer-30B~\cite{abtahizadeh2026muse}
& 73.62 & 54.81 & 46.63 & 54.18 & 58.33
& \textbf{64.83} & 73.33 & 68.67 & 65.17 \\

Gemma4-31B~\cite{team2026gemma}
& 76.26 & \textbf{72.53} & \textbf{61.90}
& \textbf{74.30} & \textbf{82.00}
& 64.09 & 73.83 & 72.00 & \textbf{73.05} \\

Qwen3.6-27B
& 73.74 & 57.43 & 51.12 & 58.98 & 64.67
& 57.27 & 72.50 & 73.33 & 65.55 \\

Qwen3-VL-32B~\cite{bai2025qwen3}
& 70.98 & 61.05 & 55.95 & 61.91 & 67.67
& 51.57 & 72.00 & 70.50 & 64.70 \\

\bottomrule
\end{tabular}%
}
\end{minipage}
\par\vspace{\floatsep}
\begin{minipage}{\textwidth}
\captionsetup{type=table}
\centering
\caption{Comparison of \textit{Baseline}, \textit{Baseline+CoT}, and ours (CASRA) across MLLM backbones on SportsMM. Best results are in bold.}
\label{tab:method_comparison}
\small
\setlength{\tabcolsep}{3.5pt}

\resizebox{\textwidth}{!}{%
\begin{tabular}{llccccccccc}
\toprule
Model
& Method
& VQA Acc.
& REC Acc.@0.5
& REC mIoU
& RES mIoU
& RES P@0.5
& Counting Acc.
& Global Cap.
& Region Cap.
& Avg \\
\midrule

\multirow{3}{*}{Gemma4-31B}
& Baseline
& 76.26
& 72.53
& 61.90
& 74.30
& 82.00
& 64.09
& 73.83
& 72.00
& 73.05 \\

& Baseline+CoT 
& 77.82
& \textbf{74.91}
& \textbf{64.38}
& 73.59
& 81.33
& 69.24
& 76.83
& 74.00
& 75.42 \\

& Ours
& \textbf{88.13}
& 73.16
& 63.02
& \textbf{75.92}
& \textbf{83.67}
& \textbf{72.01}
& \textbf{77.17}
& \textbf{78.50}
& \textbf{78.95} \\

\midrule

\multirow{3}{*}{Muse Glimmer-30B}
& Baseline
& 73.62
& 54.81
& 46.63
& 54.18
& 58.33
& \textbf{64.83}
& 73.33
& 68.67
& 65.17 \\

& Baseline+CoT
& 76.38
& 51.31
& 43.79
& 48.69
& 53.00
& 57.09
& 74.50
& \textbf{72.17}
& 63.58 \\

& Ours
& \textbf{81.41}
& \textbf{55.18}
& \textbf{47.75}
& \textbf{57.13}
& \textbf{62.00}
& 60.77
& \textbf{77.00}
& 71.67
& \textbf{67.67} \\

\midrule

\multirow{3}{*}{Qwen3.6-27B}
& Baseline
& 73.74
& 57.43
& 51.12
& 58.98
& 64.67
& 57.27
& 72.50
& 73.33
& 65.55 \\

& Baseline+CoT
& 74.94
& \textbf{68.41}
& \textbf{60.08}
& 67.49
& 74.00
& \textbf{58.93}
& 72.50
& 75.00
& 70.09 \\

& Ours
& \textbf{82.25}
& 67.04
& 59.11
& \textbf{68.99}
& \textbf{75.67}
& 58.75
& \textbf{75.00}
& \textbf{77.33}
& \textbf{72.32} \\

\midrule

\multirow{3}{*}{Qwen3-VL-32B}
& Baseline
& 70.98
& 61.05
& 55.95
& 61.91
& 67.67
& 51.57
& 72.00
& 70.50
& 64.70 \\

& Baseline+CoT
& 73.26
& 61.55
& 54.31
& 59.56
& 65.33
& 59.67
& 72.83
& 70.83
& 66.76 \\

& Ours
& \textbf{77.46}
& \textbf{66.29}
& \textbf{59.89}
& \textbf{66.17}
& \textbf{73.00}
& \textbf{64.09}
& \textbf{73.83}
& \textbf{78.17}
& \textbf{71.47} \\

\bottomrule
\end{tabular}%
}
\end{minipage}
}

\SportMMPageTop{8}{%

\begin{minipage}{\textwidth}
\captionsetup{type=table}
\centering
\caption{Comparison with agentic baselines and component ablations on SportsMM using Gemma4-31B. Best results are in bold.}
\label{tab:ablation_mask}
\small
\setlength{\tabcolsep}{3.5pt}

\resizebox{\textwidth}{!}{%
\begin{tabular}{lccccccccc}
\toprule
Method & VQA Acc. & REC Acc.@0.5 & REC mIoU & RES mIoU & RES P@0.5 & Counting Acc. & Global Cap. & Region Cap. & Avg \\
\midrule

\multicolumn{10}{l}{\textit{Agent-based Baselines}} \\
ReAct + RAG
& 77.58 & 71.79 & 61.88 & 73.81 & 81.00
& 67.22 & \textbf{77.33} & 78.67 & 74.66 \\
Plan-and-Execute + RAG
& 77.22 & 71.54 & 61.49 & 73.77 & 81.33
& 67.03 & 76.83 & 75.50 & 74.14 \\

\midrule
\multicolumn{10}{l}{\textit{Component Ablations}} \\
Full framework w/o MRC
& 83.92 & \textbf{74.91} & \textbf{64.24}
& 74.51 & 82.33 & 65.19 & 76.50
& 78.50 & 76.86 \\
Full framework w/o DC
& 87.28 & 71.66 & 62.28
& 75.86 & 83.00 & 69.43 & 75.00
& \textbf{79.00} & 77.64 \\
Full framework w/o RAG
& 79.23 & 70.29 & 61.29
& 72.01 & 79.33 & 70.53 & 74.17
& 74.67 & 74.44 \\

\midrule
Baseline
& 76.26 & 72.53 & 61.90 & 74.30 & 82.00
& 64.09 & 73.83 & 72.00 & 73.05 \\
\textbf{Full framework (CASRA)}
& \textbf{88.13} & 73.16 & 63.02
& \textbf{75.92} & \textbf{83.67}
& \textbf{72.01} & 77.17 & 78.50
& \textbf{78.95} \\
\bottomrule
\end{tabular}%
}
\end{minipage}

\par\vspace{\floatsep}
\begin{minipage}{\textwidth}
\captionsetup{type=table}
\centering
\caption{External evaluation of \textit{Baseline} and ours (CASRA) on SportR~\cite{xia2026sportr}. All values are percentages. Best results are in bold.}
\label{tab:sportr}
\small
\setlength{\tabcolsep}{3.5pt}

\begin{tabular*}{\textwidth}{@{\extracolsep{\fill}}llcccccccc@{}}
\toprule
Model & Method & Q1 & Q2 & Q3 & Q4 & Q5 & Q6 & Q7 & Avg \\
\midrule

\multirow{2}{*}{Gemma4-31B}
& Baseline & 60.96 & 22.42 & 17.30 & 26.62 & 6.33 & 27.94 & 26.38 & 31.06 \\
& Ours & \textbf{68.43} & \textbf{32.96} & \textbf{23.71} & \textbf{37.67} & \textbf{6.89} & \textbf{35.19} & \textbf{36.09} & \textbf{38.38} \\
\midrule
\multirow{2}{*}{Muse Glimmer-30B}
& Baseline & 55.35 & 24.59 & 16.51 & 20.25 & 4.28 & \textbf{59.92} & \textbf{63.68} & 32.43 \\
& Ours & \textbf{58.88} & \textbf{30.10} & \textbf{22.34} & \textbf{25.51} & \textbf{4.66} & 59.53 & 59.85 & \textbf{35.77} \\
\midrule
\multirow{2}{*}{Qwen3.6-27B}
& Baseline & 57.63 & 28.00 & 35.70 & 22.37 & 4.84 & \textbf{57.43} & 24.98 & 35.11 \\
& Ours & \textbf{65.11} & \textbf{34.72} & \textbf{42.60} & \textbf{27.48} & \textbf{6.70} & 42.32 & \textbf{37.51} & \textbf{39.60} \\
\midrule
\multirow{2}{*}{Qwen3-VL-32B}
& Baseline & \textbf{67.39} & 19.47 & 25.49 & 15.50 & \textbf{5.40} & \textbf{65.87} & 26.46 & 34.78 \\
& Ours & 66.15 & \textbf{29.37} & \textbf{31.17} & \textbf{20.13} & 5.21 & 63.71 & \textbf{29.78} & \textbf{37.39} \\
\bottomrule
\end{tabular*}
\end{minipage}
}

\begin{document}
\raggedbottom
\maketitle

\begingroup
\renewcommand{\thefootnote}{}
\footnotetext{$^{*}$Equal contributions.
$^{\dagger}$Corresponding author.}
\endgroup

\begin{abstract}
Vision-Language Models (VLMs) have achieved remarkable progress across a wide range of general-purpose tasks. However, their performance degrades significantly when applied to specialized domains such as sports, where professional domain knowledge is essential. Although a few datasets have been recently introduced for sports scenarios, they are limited by narrow task coverage and insufficient diversity in sports categories. To address these limitations, we introduce SportsMM, a comprehensive sports-scene multimodal understanding benchmark encompassing six diverse tasks, along with a significantly broader range of sports categories. Furthermore, to mitigate the challenges faced by Multimodal Large Language Models (MLLMs) in sports understanding, including the lack of domain-specific knowledge and the omission of critical visual cues, we propose Controller-Augmented Sports Reasoning Agent (CASRA), a self-aware sports reasoning agent. CASRA decomposes complex queries into structured sub-problems and integrates external domain knowledge, enabling more accurate and context-aware sports understanding. Extensive experiments on both proposed SportsMM and other public benchmarks demonstrate that our approach substantially improves the multimodal understanding capabilities of existing MLLMs in sports scenarios, paving the way towards robust and generalizable sports multimodal intelligence.
\end{abstract}
\section{Introduction}
\label{sec:intro}
\begin{figure}[!t]
    \centering
    \includegraphics[
        width=\columnwidth,
        height=0.3\textheight,
        keepaspectratio
    ]{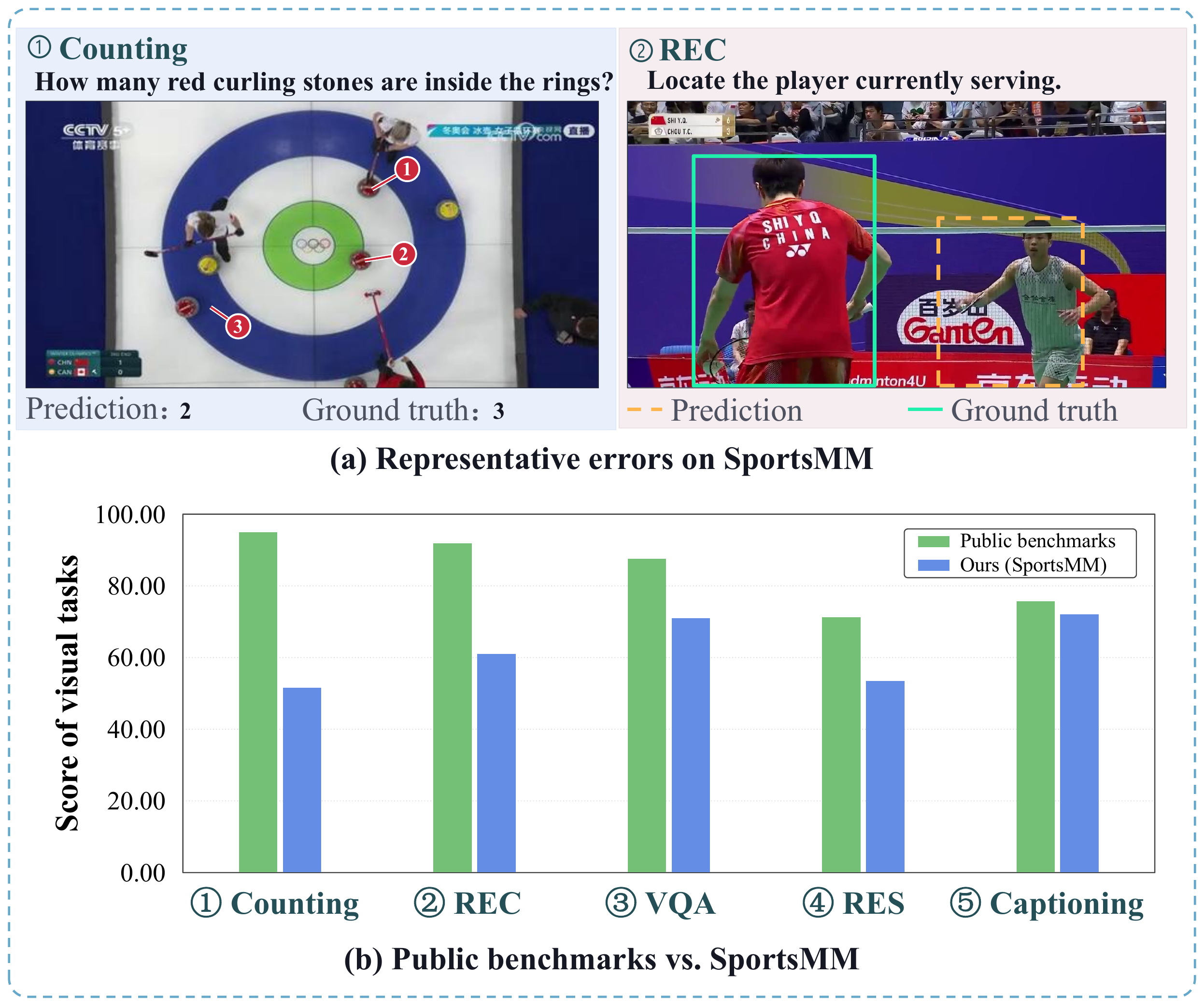}
    \caption{Multitask visual understanding challenges in SportsMM benchmark.
    (a) Representative prediction errors of Qwen3-VL-32B-Instruct on SportsMM, including miscounting objects and incorrect grounding for REC.
    (b) Model performance consistently drops on SportsMM compared with public benchmarks over  different tasks, showing that sports scenarios present unique, harder demands for visual understanding.}
    \label{fig:dataset_motivation}
\end{figure}

Recent advances in Multimodal Large Language Models (MLLMs) have led to remarkable progress in general visual understanding and vision-language interaction. By effectively integrating visual and linguistic information, MLLMs have been widely adopted across a broad range of downstream tasks, including Visual Question Answering (VQA)~\cite{antol2015vqa,goyal2017making,hudson2019gqa,yu2019deep,hu2023promptcap}, Referring Expression Comprehension (REC)~\cite{yu2018mattnet,deng2021transvg,jin2023refclip,su2024scanformer,chen2025leveraging,wu2026towards}, Referring Expression Segmentation (RES)~\cite{ye2019cross,yang2022lavt,wang2022cris,liu2023referring,dai2025deris}, Counting~\cite{chattopadhyay2017counting,ranjan2021learning,djukic2023low,dai2024referring,amini2024countgd}, Region Captioning~\cite{johnson2016densecap,yang2017dense,wu2024grit,yuan2024osprey,dwibedi2024flexcap}, Image Captioning~\cite{vinyals2015show,xu2015show,anderson2018bottom,li2022blip,peng2025matters}, and other vision-language tasks, demonstrating strong capabilities in visual perception, semantic understanding, and cross-modal reasoning. However, such general-purpose capabilities do not necessarily translate into reliable understanding of specialized domains, particularly sports scenarios, which often require fine-grained visual perception and domain-specific knowledge. As shown in Fig.~\ref{fig:dataset_motivation}, MLLMs exhibit a substantial performance drop on sports scenarios compared with existing general-purpose public benchmarks across multiple tasks. The qualitative examples further reveal their difficulties in accurately identifying and detecting sports-related targets, highlighting a significant gap between general vision-language capabilities and fine-grained sports multimodal understanding.

Although a few datasets~\cite{gao2025fsbench,singh2025let} have been recently introduced for sports scenarios, they are limited by narrow task coverage and insufficient diversity in sports categories.
To address this gap, we introduce \textbf{SportsMM}, a comprehensive benchmark for sports multimodal understanding. As illustrated in Fig.~\ref{fig:dataset_visualization}, SportsMM covers six complementary tasks, including Visual Question Answering (VQA), Referring Expression Comprehension (REC), Referring Expression Segmentation (RES), Counting, Region Captioning, and Image Captioning. By integrating diverse task types across multiple sports, SportsMM provides a unified testbed for systematically evaluating the visual perception, semantic understanding, and reasoning capabilities of MLLMs in sports scenarios.

Furthermore, to address the challenges of MLLMs in sports understanding, we propose Controller-Augmented Sports Reasoning Agent (CASRA), a training-free controller-augmented framework that coordinates visual evidence and domain-specific reasoning through dynamically constructed modular reasoning chains. CASRA comprises six specialized modules: \textit{Evidence}, \textit{Relation}, \textit{State}, \textit{Entity}, \textit{Rule}, and \textit{Target}, responsible for visual observation, spatial interaction, game-state interpretation, entity association, sport-specific rule application, and answer generation, respectively. The reasoning process is further supported by an external knowledge base containing 1,017 entries across 17 sports, which is accessed through retrieval-augmented generation (RAG)~\cite{lewis2020retrieval} when domain-specific knowledge is required. We conduct extensive experiments on the self-developed SportsMM benchmark and the public SportR benchmark across diverse MLLMs and agent baselines to evaluate the effectiveness of the proposed CASRA approach, respectively, and demonstrate consistent improvements in multitask multimodal understanding performance and generalization capability over previous models. 

Our contributions are summarized as follows:
\begin{itemize}
    \item \textbf{A comprehensive sports multimodal understanding benchmark.}
    We introduce SportsMM covering eight sports and six complementary tasks. It provides a unified testbed for systematically evaluating MLLMs in diverse sports scenarios.

    \item \textbf{A controller-augmented sports reasoning agent.}
    We present CASRA, a training-free agent that dynamically assembles reasoning modules conditioned on queries and accumulated evidence, and further incorporates RAG to inject sports knowledge. 

    \item \textbf{Extensive empirical evaluation.}
    We evaluate diverse MLLMs and agent baselines on SportsMM, demonstrating CASRA's effectiveness across different MLLMs on sports understanding. Experiments on SportR dataset further validate its generalization beyond SportsMM.
\end{itemize}
\section{Related work}
\label{sec:related_work}
\subsection{Sports Understanding}
\label{sec:related_work_1}

Early work on sports understanding focused on tasks such as soccer event spotting with CALF~\cite{cioppa2020context} and diving performance assessment with TSA~\cite{xu2022finediving}.\ Later work addressed automatic commentary generation with MatchTime~\cite{rao2024matchtime}, tactical prediction and recommendation with TacticAI~\cite{wang2024tacticai}, and multi-task soccer understanding with MatchVision~\cite{rao2025towards}.\ Recent work such as SportR~\cite{xia2026sportr} examines how multimodal large language models (MLLMs) combine visual evidence with domain knowledge to answer sports questions.
Despite these advances, existing research remains fragmented across individual tasks and sports disciplines, lacking a unified benchmark for comprehensive evaluation of multimodal sports understanding and reasoning. To bridge this gap, we introduce SportsMM, a comprehensive benchmark spanning multiple tasks and sports disciplines to evaluate the generalization and reasoning capabilities of MLLMs across diverse sporting contexts.

\subsection{Sports Benchmarks}
\label{sec:related_work_2}

Existing sports benchmarks evaluate a range of capabilities, including event analysis, sports knowledge, and multimodal reasoning. SoccerNet~\cite{giancola2018soccernet} evaluates video event recognition and localization, while SportsMOT~\cite{cui2023sportsmot} benchmarks multi-object tracking across sports. SportQA~\cite{xia2024sportqa} introduces text-based sports QA, SPORTU~\cite{xia2025sportu} evaluates video understanding, and FSBench~\cite{gao2025fsbench} focuses on figure skating. More recently, SoccerBench~\cite{rao2025multi} evaluates soccer understanding, CultSportQA~\cite{singh2025let} assesses cultural and multilingual sports knowledge, SportR~\cite{xia2026sportr} examines cross-sport rule and tactical reasoning, and CourtSI~\cite{yang2026stepping} targets spatial intelligence. However, existing benchmarks suffer from limited task diversity and sports coverage. To address these limitations, we introduce SportsMM, which unifies a rich set of image understanding tasks across various sports.

\subsection{Large Language and Multimodal Agents}
\label{sec:related_work_3}

Agents have evolved from text-based problem-solving towards multimodal understanding and domain-specific applications. ReAct~\cite{yao2022react} integrates reasoning and action for tool-augmented problem-solving, while VisProg~\cite{gupta2023visual} and ViperGPT~\cite{suris2023vipergpt} leverage executable programs to address compositional visual tasks. Subsequent frameworks, including MM-REACT~\cite{yang2023mm} and AutoGen~\cite{wu2023autogen}, extend agent capabilities through multimodal expert integration and multi-agent collaboration. VideoAgent~\cite{fan2024videoagent} further introduces memory-based reasoning for long-video understanding. In sports understanding, SoccerAgent~\cite{rao2025multi} combines domain knowledge, specialized tools, and collaborative task decomposition to answer soccer-related questions. However, the ability of a unified agent framework to support diverse image understanding tasks across multiple sports remains underexplored. To address this gap, we introduce Controller-Augmented Sports Reasoning Agent, enabling more accurate and context-aware sports understanding.
\section{Proposed Benchmark: SportsMM}
\label{sec:benchmark}

\subsection{Dataset Construction}

\noindent\textbf{Query Construction.}\ Guided by spatial relations, sports rules, and visible match states, and supported by web search, Qwen3.8 generates full-image captions and VQA/counting queries. For regions, it identifies object categories to prompt SAM~3~\cite{carion2026sam} for candidate boxes and masks. Qwen3.8 then uses these three dimensions to select an instance and generate its referring expression. The instance's box and mask provide REC and RES labels, respectively.

\noindent\textbf{Annotation and Review.} Given the image and task query, Qwen3.8 generates VQA answers, non-negative integer counts and region captions, then checks their consistency with these inputs. All annotations are manually reviewed, with errors corrected if possible and unreliable samples discarded. Finally, the dataset retains accepted and corrected annotations.

\subsection{Dataset Analysis}
\begin{figure}[t]
    \centering
    \includegraphics[width=\columnwidth]{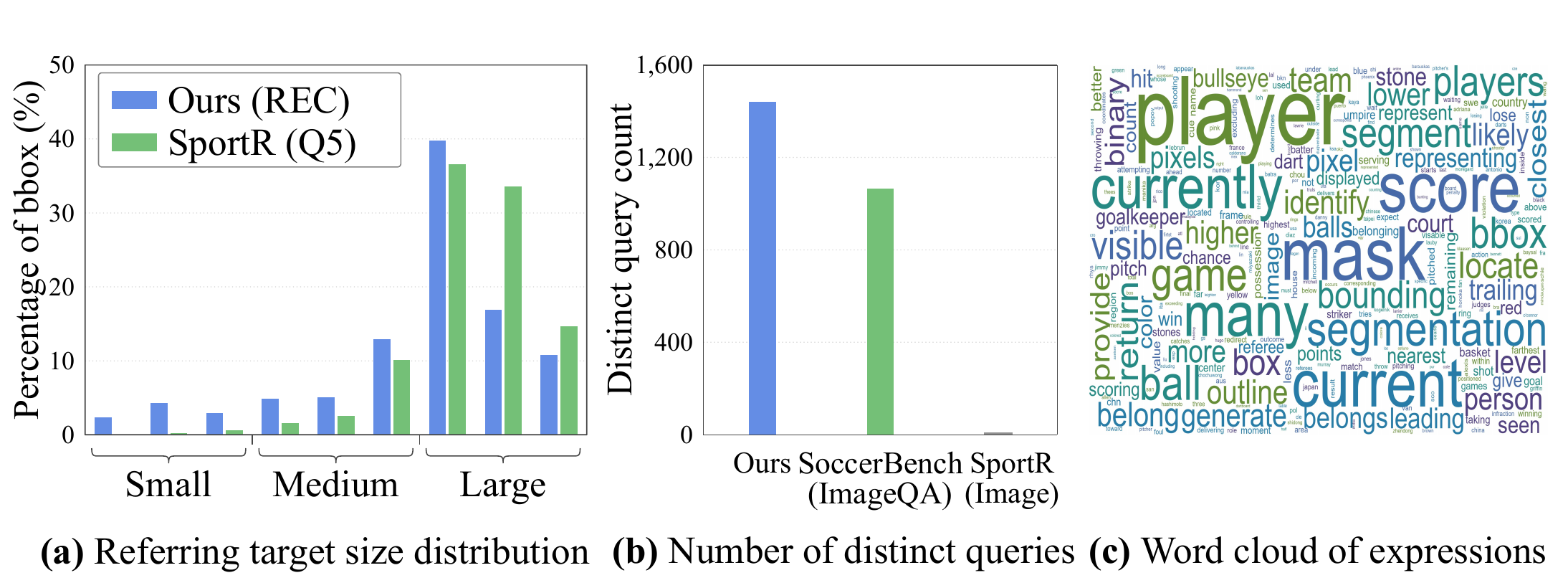}
    \caption{Dataset analysis.
    (a) Target size distribution for SportsMM REC and SportR Q5~\cite{xia2026sportr};
    (b) Distinct query counts;
    (c) Word cloud of SportsMM queries after removing duplicate queries and stopwords.}
    \label{fig:analysis}
\end{figure}

SportsMM contains 10,101 task annotations across 9,109 images. We analyze the dataset in terms of target size distribution, query diversity, and query vocabulary in Fig.~\ref{fig:analysis}.

\noindent\textbf{Target Size Distribution.} We analyze target sizes based on bounding-box areas (\(A\)) in the original images in Fig.~\ref{fig:analysis} (a), following COCO-style thresholds~\cite{lin2014microsoft}: small (\(A<32^{2}\)), medium (\(32^{2}\leq A<96^{2}\)), and large (\(A\geq96^{2}\)). Small and medium targets account for 32.55\% of SportsMM REC, substantially higher than 15.15\% in SportR Q5~\cite{xia2026sportr}. This greater proportion of smaller targets introduces additional grounding challenges, requiring fine-grained visual perception and precise bounding-box prediction.

\noindent\textbf{Query Diversity.} We compare the number of distinct queries across SportsMM, SoccerBench ImageQA, and SportR benchmarks in Fig.~\ref{fig:analysis} (b), which contain 1,440, 1,065, and 7 distinct queries respectively. For SportsMM, the substantially larger query vocabulary demonstrates greater linguistic diversity, exposing models to a wider range of instructions for understanding sports scenarios.

\noindent\textbf{Query Vocabulary.} Fig.~\ref{fig:analysis} (c) shows vocabularies after query deduplication and stopword removal under the same task setting used for query diversity analysis. SoccerBench ImageQA emphasizes player knowledge and match information (\ie, \emph{player}, \emph{club}, \emph{goals}, \emph{season}, \emph{appearances}). SportR Image focuses on rules and tactics (\ie, \emph{infraction}, \emph{foul}, \emph{penalty}), including offensive and defensive formations. SportsMM spans broader vocabulary covering sports entities (\ie, \emph{player}, \emph{ball}), grounding and segmentation (\ie, \emph{bbox}, \emph{mask}, \emph{segmentation}), and match-state and spatial concepts (\ie, \emph{score}, \emph{current}, \emph{closest}). This breadth reflects its broader task coverage, combining sports semantics with grounding, segmentation, counting, and spatial reasoning for comprehensive sports multimodal understanding.

\subsection{Comparison with Existing Datasets}
Table~\ref{tab:comparison} compares sports benchmarks across modalities, sport coverage, supported tasks, and understanding dimensions. Among the compared benchmarks, SportsMM is the only one that supports all six tasks within a unified multi-sport image--text setting, while covering spatial, rule, and game-state understanding. Its task coverage spans VQA, REC, RES, Counting, and Global and Region Captioning. SportsMM also contains 9,109 images, approximately 1.90 times more than the latest SportR benchmark, offering a larger evaluation pool.
\section{The Proposed Controller-Augmented Sports Reasoning Agent (CASRA)}

\label{sec:sportagent}

Sports understanding requires complex rule-aware reasoning~\cite{wei2022chain}, yet conventional CoT often lacks structured reasoning control, leading to costly supervision, entangled reasoning processes, and redundant inference. To address these limitations, we introduce Controller-Augmented Sports Reasoning Agent (CASRA), which leverages a frozen MLLM to adaptively compose and execute specialized reasoning modules, as illustrated in Fig.~\ref{fig:sportagent_framework}.

\subsection{Formulation}
\label{sec:formulation}
Given an image \(I\), an instruction \(q\), and a task type \(\tau\), the CASRA agent produces a reasoning trajectory \(\Gamma\) and a task prediction \(\hat y\), formulated as
\begin{equation}
(\Gamma,\hat y)
= \operatorname{CASRA}(I,q,\tau;\mathcal M,\mathcal K),
\label{eq:framework}
\end{equation}
where $\mathcal M$ is the reasoning module set, $\mathcal K$ is the sports knowledge base, and $\Gamma$ records the executed modules in order.

\subsection{Dynamic Controller}
\label{sec:controller}
To address the redundant reasoning during inference  caused by the lack of an explicit early-stopping mechanism in CoT, we introduce a controller that uses the information accumulated so far to select the next reasoning module or terminate the reasoning process.

\subsubsection{Composable Reasoning Modules}
\label{sec:modules}
Reasoning chains in sports scenarios primarily involve six dimensions, including visual evidence acquisition, relation analysis, game-state interpretation, entity association, rule application, and final output generation. We therefore design six corresponding modules that share a pretrained MLLM. The following describes the six specialized modules, each governed by dedicated instructions that define its inputs, reasoning operations, and output format to ensure structured, task-specific outputs.

\noindent\textbf{Evidence.} Collects task-relevant text, numbers, object attributes, and spatial positions from the image into an explicit evidence set.

\noindent\textbf{Relation.} Identifies spatial relationships and physical interactions among task-relevant entities, including proximity, contact, overlap, and relative direction.

\noindent\textbf{State.} Interprets visual evidence as game states, such as mapping scoreboard entries to the corresponding players' or teams' scores.

\noindent\textbf{Entity.} Links a text-described entity to its image instance and represents the association with a bounding box.

\noindent\textbf{Rule.} Applies task-relevant criteria to the reasoning history to determine outcomes such as the match winner or whether a foul has occurred.

\noindent\textbf{Target.} Returns a non-empty answer derived from the reasoning history. If no such answer is available, the shared MLLM answers directly from the original image and question. For RES, call sam3~\cite{carion2026sam} to generate a mask.

\subsubsection{Reasoning History}
The history $H_{t-1}$ stores the reasoning results generated by modules executed before step $t$. However, accumulating these results may introduce redundant information and increase the context burden. Therefore, we further compress the history as follows:
\begin{equation}
    \bar H_{t-1}=\operatorname{Compact}(H_{t-1}).
    \label{eq:history}
\end{equation}

\subsubsection{Next-Module Selection}
The controller is implemented using the shared MLLM. Given the question $q$, task type $\tau$, and compressed reasoning history $\bar H_{t-1}$, it determines whether the accumulated information is sufficient to produce the requested output. If further reasoning is needed, it selects the next reasoning module; otherwise, it selects the termination action $\mathrm{STOP}$. This decision is expressed as
\begin{equation}
\mathcal C_\theta(q,\tau,\bar H_{t-1}) =
\begin{cases}
    m_t, & \text{continue}, \\
    \mathrm{STOP}, & \text{otherwise},
\end{cases}
\label{eq:controller}
\end{equation}
where $\theta$ denotes the fixed parameters of the MLLM and $m_t\in\mathcal M$ denotes the next module selected to obtain the information still needed.

\subsection{Modular Reasoning Chain Construction}
\label{sec:construction}
To enhance dimension-specific reasoning and facilitate the construction of structured reasoning chains in sports scenarios, we propose the Modular Reasoning Chain (MRC). MRC adaptively composes modules from $\mathcal M$ into an input-specific reasoning chain, guided by the relevant domain knowledge.

\subsubsection{Zero-Shot Chain Construction}
\label{sec:zero-shot}
The reasoning chain is constructed one step at a time, starting from an empty history $H_0$ and trajectory $\Gamma_0$. At time step $t$, the controller uses the question $q$, task type $\tau$, and compressed history $\bar H_{t-1}$ to select a module or terminate the process. When a module $m_t\in\mathcal M$ is selected, it receives the accumulated history $\bar H_{t-1}$ together with the inputs required for its reasoning operation and produces a structured result $z_t$. The result is appended to the history as $H_{t}$, and the executed module is recorded in the trajectory as $\Gamma_{t}$. For each step at which a module is selected, this process is expressed as
\begin{equation}
\begin{alignedat}{2}
    &m_t      &\; &= \mathcal C_\theta(q,\tau,\bar H_{t-1}),\\
    &z_t      &\; &= \mathcal E_{m_t}(q,x_t^{(m_t)},\bar H_{t-1},\mathcal R_t),\\
    &H_t      &\; &= H_{t-1}\mathbin{\Vert}[(m_t,z_t)],\\
    &\Gamma_t &\; &= \Gamma_{t-1}\mathbin{\Vert}[m_t].
\end{alignedat}
\label{eq:construction}
\end{equation}
Here, $\mathcal E_{m_t}$ denotes the execution procedure of the selected module, $x_t^{(m_t)}$ equals the image $I$ when visual inspection is required and $\varnothing$ otherwise, and $\mathcal R_t$ denotes the retrieved knowledge used at that step, if any. The symbol $\Vert$ denotes sequence concatenation. After each execution, the controller evaluates the updated history. If it selects another module, the above process continues; otherwise, it returns the current result $z_t$ as the final prediction $\hat y$ and terminates the chain:
\begin{equation}
\begin{cases}
    \text{continue}, & \mathcal C_\theta(q,\tau,\bar H_t)\in\mathcal M,\\
    \hat y=z_t, & \mathcal C_\theta(q,\tau,\bar H_t)=\mathrm{STOP}.
\end{cases}
\label{eq:termination}
\end{equation}

\subsubsection{Knowledge-Guided Execution}
\label{sec:knowledge}
To supplement sports knowledge that may be missing from the pretrained MLLM, we construct an external knowledge base $\mathcal K$ containing 1,017 entries across 17 sports. It covers a broad range of sports knowledge, including scoring conventions, game-state interpretation, entity roles, playing environments, equipment, and sport-specific rules.

At time step $t$, when the selected module $m_t$ encounters information that it cannot interpret using the available context and the MLLM's internal knowledge, it constructs retrieval queries $u_{t,j}$ from unresolved information and current reasoning history. The results of these queries are combined into the retrieved context used at the current step:
\begin{equation}
\mathcal R_t
=\bigcup_j\operatorname{TopK}_{d\in\mathcal K}
\left[\operatorname{sim}\bigl(e(u_{t,j}),e(d)\bigr)\right],
\label{eq:retrieval}
\end{equation}
where $j$ indexes the queries issued at step $t$, $d$ denotes a knowledge entry, $e$ is a sentence encoder, and $\operatorname{sim}$ is cosine similarity. The operator $\operatorname{TopK}$ returns the highest-ranked knowledge entries for each query. The retrieved context $\mathcal R_t$ is supplied to $\mathcal E_{m_t}$ in Eq.~\ref{eq:construction} to support the module's reasoning and generation of $z_t$. If no external knowledge is needed, $\mathcal R_t=\varnothing$.
\section{Experiments}
\label{sec:experiments}

We benchmark diverse MLLMs on SportsMM to assess their capabilities and limitations, with results reported in Table~\ref{tab:baseline}. We evaluate CASRA across multiple MLLM backbones, with cross-backbone comparisons reported in Table~\ref{tab:method_comparison}, agent comparisons and component ablations in Table~\ref{tab:ablation_mask}, and generalization results on SportR~\cite{xia2026sportr} in Table~\ref{tab:sportr}.

\subsection{Experimental Settings}
\label{sec:experimental_settings}

\textbf{Sampling protocol.}
For each task, we draw a 10\% subset of the data without replacement for each of three random seeds and report the mean results. All methods use the same sampled subsets.

\noindent\textbf{Compared methods.}
We evaluate 11 representative MLLMs to comprehensively benchmark their performance and the effectiveness of the proposed CASRA. These models encompass both closed-source and open-source MLLMs, including three closed-source models (Claude Sonnet 4.6, GPT-5.6-luna, and GPT-5.4-mini) and eight open-source models (InternVL3-38B, LLaVA-NeXT-34B, Qwen2.5-VL-7B-Instruct, InternVL3-8B, Muse Glimmer-30B, Gemma4-31B, Qwen3.6-27B, and Qwen3-VL-32B).

\noindent\textbf{Evaluation metrics.}
VQA uses automatic answer matching with human adjudication of semantic equivalence~\cite{kamalloo2023evaluating}. REC accuracy and RES P@0.5 measure the proportion of boxes and masks with IoU $>0.5$ against the ground truth, respectively; Counting uses exact integer accuracy. Captions are manually scored: 0 for incorrect or hallucinated content, 0.5 for partially correct content without hallucinations, and 1 for fully correct, visually grounded content. We average each task's results across batches and report the Avg as the sample-weighted score across six tasks, excluding the separately reported REC and RES mIoU.

\subsection{Results on SportsMM Benchmark}
\label{sec:benchmark_evaluation}

Table~\ref{tab:baseline} presents the performance of representative closed-source and open-source MLLMs across six tasks in SportsMM, revealing distinct strengths and weaknesses among different models. Among them, Gemma4-31B achieves the best overall performance, leading in REC and RES, while Claude Sonnet 4.6 excels in VQA and Region Captioning tasks. InternVL3-38B achieves the highest Global Captioning score, while Muse Glimmer-30B performs the best in Counting task. Overall, models generally exhibit stronger performance in VQA and Captioning, whereas REC and Counting remain more challenging, with substantial variations in localization and segmentation performance across models. These findings unveil the limitations of existing MLLMs in achieving holistic sports understanding, motivating the development of stronger models with balanced capabilities across diverse tasks.

\subsection{Evaluation of the Proposed CASRA}
\label{sec:cross_backbone}
\subsubsection{Effectiveness across different MLLMs}
Table~\ref{tab:method_comparison} presents a comprehensive comparison of CASRA against the \textit{Baseline} and \textit{Baseline+CoT} across four representative MLLM backbones. CASRA consistently achieves the best overall performance on all four backbones, demonstrating its effectiveness across diverse model architectures. In particular, it brings consistent improvements in VQA and RES, achieving the highest scores in both tasks across all backbones. It also substantially improves captioning performance, particularly in Global and Region Captioning, while maintaining competitive results on REC and Counting. These results demonstrate that CASRA can effectively enhance multimodal understanding beyond individual model architectures, highlighting its strong adaptability and generalizability across different MLLMs.

\subsubsection{Agent Comparison and Ablation Study}
\label{sec:ablation}

Table~\ref{tab:ablation_mask} compares CASRA with ReAct and Plan-and-Execute using the same backbone, knowledge base, and comparable visual tools, while evaluating the contributions of MRC, DC, and RAG. CASRA achieves higher overall performance than ReAct and Plan-and-Execute on sports understanding tasks, demonstrating the advantages of its specialized reasoning framework in addressing the diverse perception and reasoning demands for sports scenarios. Replacing MRC with RAG and CoT leads to a decline in overall performance, highlighting the value of decomposing complex tasks into specialized reasoning modules. Similarly, removing DC—thereby enforcing a fixed execution order for the modules—results in a performance drop, which underscores the importance of adaptive module selection. Furthermore, the removal of RAG leads to a significant performance degradation across all six tasks, confirming the value of incorporating retrieved knowledge to supplement the model’s internal parametric knowledge. In summary, these results indicate that modular reasoning, dynamic control, and knowledge retrieval play complementary roles in multimodal sports understanding tasks.

\subsubsection{Generalization Evaluation on Public SportR}
\label{sec:sportr}
To further evaluate the generalization of CASRA, we conduct experiments on the public SportR benchmark. Following its official semantic evaluation protocol, we use three updated judges (GPT-5.4, Claude Sonnet 5.5, and Gemini 3.8 Flash) to score model responses, with the final score averaged across all three judges. As shown in Table~\ref{tab:sportr}, CASRA achieves higher overall scores across all four backbones, with consistent improvements in foul classification, penalty prediction, and free-form explanation. It also improves defensive tactic identification across most backbones. These results demonstrate that CASRA generalizes beyond SportsMM to external sports benchmarks, highlighting its effectiveness and general applicability across different scenarios.
\section{Conclusion}

In this work, we introduce SportsMM, a comprehensive sports understanding benchmark that jointly evaluates MLLMs across six complementary tasks. To advance sports understanding, we propose CASRA, a training-free sports agent that adaptively orchestrates reasoning modules to address diverse task requirements. Extensive experiments demonstrate that CASRA consistently outperforms direct answering, CoT prompting, and general-purpose agents on the SportsMM benchmark, with its performance gains further validated on the external SportR benchmark. SportsMM and CASRA establish a comprehensive benchmark and an adaptive reasoning agent framework, offering a promising direction for developing more capable and generalizable models towards sports multimodal understanding.
\section*{LLM Usage Statement}
We used an MLLM to generate initial SportsMM annotations, with all samples manually reviewed, errors corrected, and unreliable samples discarded. The LLM judges specified in our SportR evaluation scored model responses. We used LLM assistance with English writing and LaTeX formatting.
{
    \small
    \bibliographystyle{ieeenat_fullname}
    \bibliography{main}
}

\end{document}